\documentclass[10pt,twocolumn,letterpaper]{article}

\usepackage[pagenumbers]{cvpr} 
 
\usepackage{multirow}

\definecolor{cvprblue}{rgb}{0.21,0.49,0.74}
\usepackage[pagebackref,breaklinks,colorlinks,allcolors=cvprblue]{hyperref}

\def\paperID{*****} 
\def\confName{CVPR}
\def\confYear{2026}

\title{Coordinate-Reshaped Triplane Video Representation
for Dynamic Gaussian Splatting Compression
\thanks{
\copyright~2026 IEEE. Personal use of this material is permitted.
Permission from IEEE must be obtained for all other uses,
in any current or future media, including reprinting/republishing
this material for advertising or promotional purposes,
creating new collective works, for resale or redistribution
to servers or lists, or reuse of any copyrighted component
of this work in other works.
\\
This is the author-accepted version of the paper published in
the IEEE/CVF Conference on Computer Vision and Pattern
Recognition (CVPR) Workshops, 2026, pp. 239--247.
}
}

\author{
Dae Yeol Lee \quad
Birendra Kathariya \quad
Tsung-Wei Huang \quad
Guan-Ming Su \quad
Peng Yin\\
Dolby Laboratories, Inc., USA\\
{\tt\small \{dvlee, birendra.kathariya, tsung-wei.huang\}@dolby.com, guanmingsu@ieee.org, pyin@dolby.com}
}

\begin{document}
\maketitle
\begin{abstract}
Triplane-based representations enable efficient compression of dynamic 3D Gaussian Splatting (3DGS) by encoding Gaussian attributes as structured 2D feature videos. However, standard triplane projection under limited resolution fails to provide sufficient feature separability in dense regions while underutilizing sparse areas, leading to limited representation capacity.
We propose a coordinate-reshaped triplane representation that adapts the projection of 3D anchor coordinates according to local scene complexity, enabling more efficient use of fixed-resolution triplanes. The coordinate mapping is parameterized using compact metadata stored in a lightweight lookup table (LUT), introducing minimal transmission overhead. 
To ensure temporal stability as the LUT is updated to reflect changes in local anchor density across refresh periods, we map triplane features to a common coordinate space and introduce an inter-consistency loss to maintain feature coherence within and across LUT updates.
Experiments demonstrate that the proposed method delivers high-quality novel-view rendering while maintaining strong compression efficiency, achieving competitive performance against state-of-the-art methods.


\end{abstract}    
\section{Introduction}
\label{sec:intro}

3D Gaussian Splatting (3DGS) ~\cite{3DGS} has gained widespread attention for volumetric scene modeling due to its efficient training and fast rendering enabled by differentiable rasterization. However, its fully explicit representation of independent 3D Gaussians does not effectively capture spatio-temporal correlations among primitives, posing challenges for compact transmission, especially in dynamic scenes.
Recent work has explored several directions for improving the representation and compression of 3D Gaussian Splatting (3DGS)~\cite{survey1,survey2,survey3}. One line of work focuses on more compact and structured representations. For example, Scaffold-GS~\cite{sgs} and HAC~\cite{hac} introduce anchor-based formulations where shared features are encoded across multiple neural Gaussians to better exploit spatial redundancy. CSTG \cite{cstg}, and C3DGS~\cite{Niedermayr_2024_CVPR} introduce quantization and entropy coding strategies to reduce model size. Other works exploit temporal redundancy in dynamic scenes using deformable 3DGS~\cite{luiten2023dynamic, Yang_2024_CVPR, li2024spacetime, wu20244d}, where Gaussian attributes undergo time-dependent deformations. Several approaches leverage mature image~\cite{alakuijala2020benchmarking} and video codecs~\cite{bross2021developments} for compression. For example, SOG~\cite{sog} sorts Gaussians by opacity, quantizes their attributes, organizes them into 2D grids via Parallel Linear Alignment Sorting (PLAS), and compresses them with JPEG-XL. Similarly, $V^3$~\cite{v3} enhances inter-frame consistency using entropy regularization, then arranges attributes into 2D planes using Morton sorting to apply AVC/H.264 compression. While effective, these approaches primarily rely on spatial reordering to improve compressibility, without explicitly modeling the underlying scene structure. A particularly promising direction leverages triplanes for dynamic 3DGS representation. CodecGS~\cite{lee2025compression3dgaussiansplatting} and TV-GS~\cite{tvgs} encode Gaussian attributes as structured 2D triplane feature videos that preserve scene geometry, enabling spatial and temporal redundancy to be effectively exploited by standard video codecs. Their compatibility with existing transmission pipelines also makes the approaches highly deployable.

\begin{figure*}[t]
\centering
\includegraphics[width=1\textwidth]{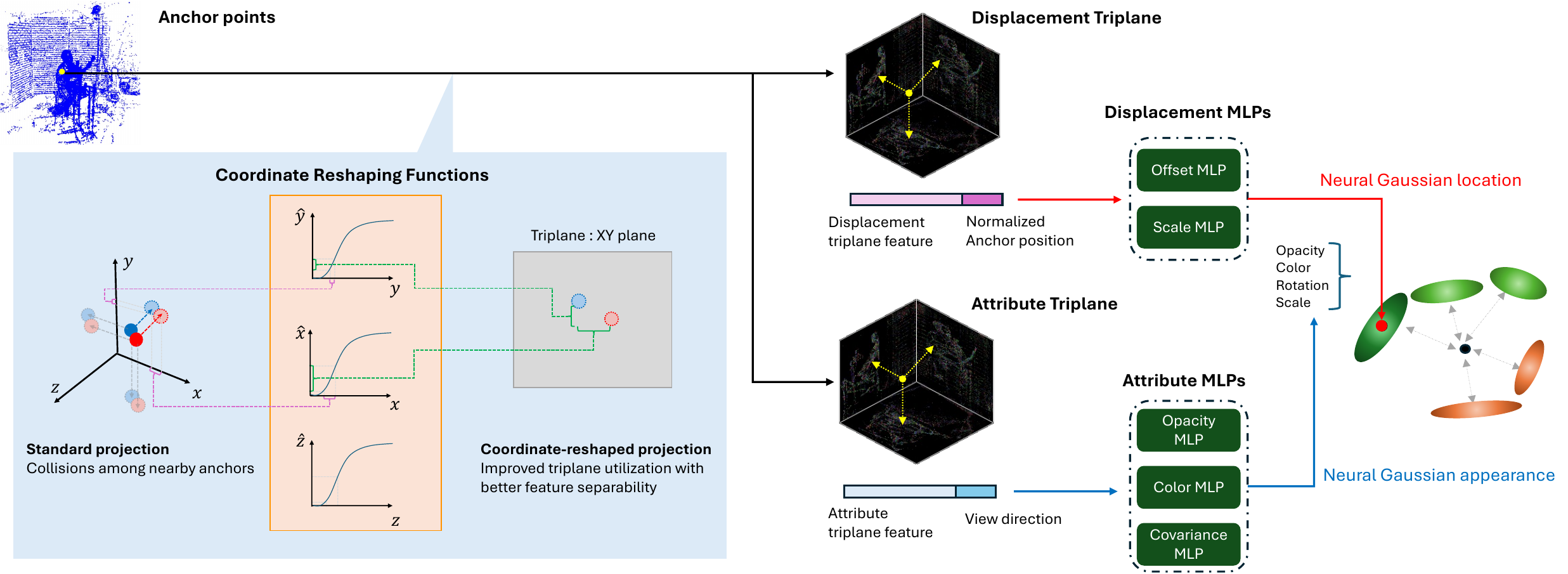}
\caption{\label{fig1:flowchart} Triplane video-based Gaussian Splatting framework (TV-GS). The blue box presents the proposed coordinate reshaping method for scene complexity–aware triplane projection for improved triplane utilization.}
\end{figure*}

Triplane-based representations enable more compact modeling by replacing per-Gaussian attributes with shared features defined on structured 2D grids. However, the fidelity of this representation critically depends on the resolution and expressive capacity of the triplane. Because features are defined only at discrete grid locations, 3D points interpolate from neighboring cells. At low triplane resolutions, spatially close points may therefore obtain nearly identical features, even when they are visually or semantically distinct and should yield different Gaussian attributes. Increasing the triplane resolution improves spatial discrimination but incurs higher transmission cost. Consequently, many approaches adopt a fixed grid resolution regardless of scene complexity, which can lead to underrepresentation in densely populated or highly detailed regions. To better utilize a fixed-resolution grid, some works apply spatial contraction functions \cite{merf, contraction2, mipnerf360} that map unbounded world coordinates into a bounded spatial domain. However, these mappings are defined as identity functions within a predefined radius and apply nonlinear compression only outside it. Therefore, they do not adaptively redistribute coordinates within the scene according to local density. Clustered regions may still lack sufficient discriminative precision for fine details, while sparse areas remain underutilized. To overcome this limitation, we propose a coordinate-reshaped triplane video representation for dynamic Gaussian Splatting that adapts to local scene complexity to better utilize limited triplane resolution, enabling a compact and high-quality representation. Our method is general and can be integrated into existing triplane-based frameworks such as \cite{tvgs, lee2025compression3dgaussiansplatting}. In this paper, we build upon the TV-GS \cite{tvgs} framework as our baseline, which leverages anchor-based neural Gaussians on triplanes for dynamic scene modeling and integrates video compression for efficient transmission. The key contributions of this work are as follows:

\begin{itemize}

\item We propose an adaptive coordinate reshaping strategy that projects 3D anchor coordinates onto triplanes based on local scene complexity, compacting sparse regions and spreading densely clustered regions within the feature grid to improve feature separability and novel view synthesis (NVS) performance under limited triplane resolution.

\item We represent the reshaping function with compact metadata using a lightweight lookup table (LUT) that stores a small set of per-axis parameters, enabling adaptive projection with minimal overhead.

\item We present strategies for temporal stability, including aligning the LUT refresh period (LRP) with the video codec's intra period to prevent structural fluctuations in triplane mappings affecting compression efficiency. At LRP boundaries, we align the previous and updated coordinate spaces via their corresponding LUTs to transfer triplane features for proper initialization and convergence. We also apply a triplane inter-consistency loss within and across LRPs under aligned coordinate spaces to ensure feature coherence and stable rendering quality.
\end{itemize}

\begin{figure}[t]
  \centering

   \includegraphics[width=1.0\linewidth]{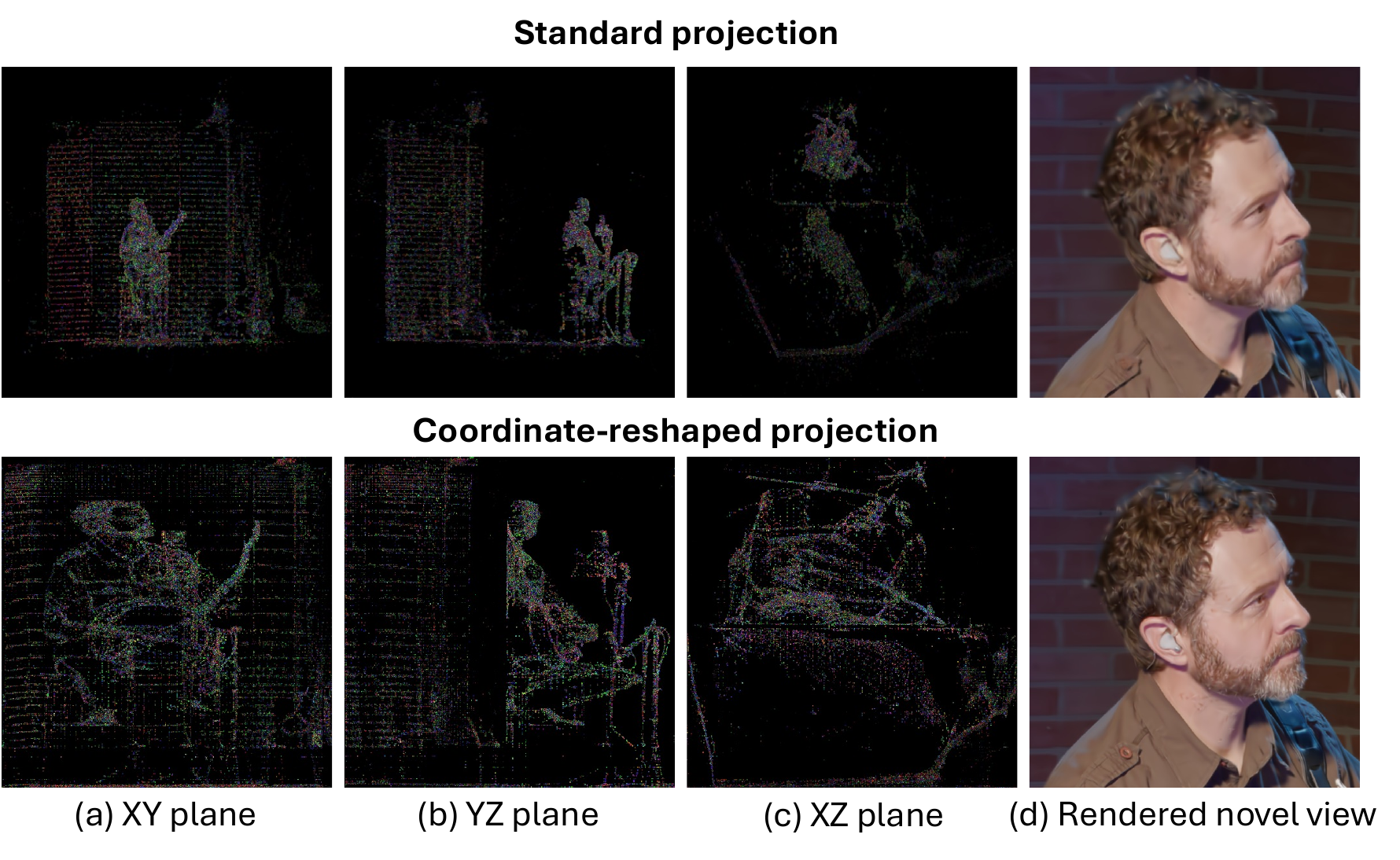}

   \caption{
    Comparison between standard projection (top row) and coordinate-reshaped projection (bottom row): (a)–(c) XY, YZ, and XZ triplanes; (d) rendered novel view. Details are best viewed when zoomed in.}
   \label{fig2:triplane_viz}
\end{figure}

\section{Triplane Video based Gaussian Splatting (TV-GS)}
\label{sec2}


TV-GS~\cite{tvgs} builds upon the anchor-based neural Gaussian representation~\cite{sgs} and introduces a triplane video-based framework for dynamic volumetric scenes compatible with conventional 2D video codecs. As shown in Fig.~\ref{fig1:flowchart}, the representation consists of (1) a set of anchor points $\mathbf{x}_v \in \mathbb{R}^3$, where $v$ denotes the anchor index; and (2) two types of triplanes: displacement triplanes $\mathbf{M}^D = \{\mathbf{M}_{XY}^D, \mathbf{M}_{YZ}^D, \mathbf{M}_{XZ}^D\}$ that encode features used to predict neural Gaussians' relative position from each anchor, and attribute triplanes $\mathbf{M}^A = \{\mathbf{M}_{XY}^A, \mathbf{M}_{YZ}^A, \mathbf{M}_{XZ}^A\}$ that encode features for predicting neural Gaussian appearance. (3) The MLPs are lightweight two-layer networks that interpret these triplane features and decode them into neural Gaussian attributes, including position, opacity, color, rotation, and scale.

Once the representation is trained, the anchors are compressed using octree~\cite{Graziosi2020AnOO} coding, while the MLPs are quantized and compressed using LZMA~\cite{Salomon:2007:DCC} coding. There are six triplanes corresponding to the $XY$, $YZ$, and $XZ$ axes for both attribute and displacement branches. Each triplane has dimensions $c \times h \times w$, where $c$, $h$, and $w$ denote the channel dimension, height, and width of each plane, respectively. These planes are quantized and packed side-by-side into the luma channel ($Y$) of a 10-bit 4:2:0 video sequence, and subsequently compressed using a standard video codec such as High Efficiency Video Coding (HEVC)~\cite{6316136} or Versatile Video Coding (VVC)~\cite{9503377}. Further details on packing and compression are provided in~\cite{tvgs}.

At the decoder side, the compressed bitstreams are decoded to reconstruct the anchors, MLPs and triplanes. Given a camera pose, the set of visible anchors 
$v \in \mathcal{V}$ is determined. For each visible anchor, the normalized anchor position $\hat{\mathbf{x}}_v$, with each coordinate in $[0,1]$, is projected onto the $XY$, $YZ$, and $XZ$ planes. Feature maps are bilinearly interpolated from each plane and 
concatenated, resulting in displacement and attribute feature vectors 
\begin{equation}
\mathbf{f}_v^{D}
= \operatorname{concat}_{J \in \{XY,XZ,YZ\}}
\mathbf{f}_{J,v}^{D},
\end{equation}
\begin{equation}
\mathbf{f}_v^{A}
= \operatorname{concat}_{J \in \{XY,XZ,YZ\}}
\mathbf{f}_{J,v}^{A}.
\end{equation}
where $\mathbf{f}_{J,v}^{D}, \mathbf{f}_{J,v}^{A} \in \mathbb{R}^{c}$ denote the displacement and attribute features, respectively, extracted for anchor $v$ from triplane $J$, where $J \in \{XY, XZ, YZ\}$ indicates the corresponding axis pair. The concatenated displacement and attribute features across the three triplanes are denoted by $\mathbf{f}_v^{D}, \mathbf{f}_v^{A} \in \mathbb{R}^{3c}$. For each anchor $v$, we spawn $N_k$ neural Gaussians indexed by $k = 0, \dots, N_k - 1$ (we use $N_k = 10$).

The displacement MLPs consist of two separate networks: an offset MLP and a scale MLP. Both take $\mathbf{f}_v^{D}$ and $\hat{\mathbf{x}}_v$ as input. The offset MLP predicts $N_k$ offsets $\mathbf{o}_{v,k} \in \mathbb{R}^3$, while the scale MLP predicts anchor-wise modulation vectors: a position scale $\mathbf{l}_v \in \mathbb{R}^3$ and a size scale $\mathbf{m}_v \in \mathbb{R}^3$.
The attribute MLPs (opacity, color, and covariance MLPs) take 
$\mathbf{f}_v^{A}$ and the viewing direction as input to 
model view-dependent appearance. They output color 
$\mathbf{c}_{v,k} \in \mathbb{R}^3$, opacity 
$\alpha_{v,k} \in \mathbb{R}$, and covariance parameters 
$\mathbf{s}_{v,k} \in \mathbb{R}^3$ (scale) and 
$\mathbf{q}_{v,k} \in \mathbb{R}^4$ (rotation quaternion).

In summary, the position and appearance of each neural Gaussian are determined as follows, and the resulting Gaussians are rasterized to produce the rendered view:
\begin{align}
\text{Position:}\quad
\boldsymbol{\mu}_{v,k}
  &= \mathbf{x}_v + \mathbf{o}_{v,k} \ \mathbf{l}_v, 
  \label{eq:ng-pos} \\
\text{Color:}\quad
\mathbf{c}_{v,k}, 
  \label{eq:ng-col} \\
\text{Opacity:}\quad
\alpha_{v,k}, 
  \label{eq:ng-alpha} \\
\text{Rotation:}\quad
\mathbf{q}_{v,k}, 
  \label{eq:ng-rot} \\
\text{Scale:}\quad
\hat{\mathbf{s}}_{v,k}
  &= \mathbf{s}_{v,k} \mathbf{m}_v .
  \label{eq:ng-scale}
\end{align}

\section{Proposed Method}
TV-GS \cite{tvgs} leverages triplanes as a compact representation for per-anchor features in 3D space. However, when anchors are densely clustered within a narrow coordinate range, the standard projection struggles to distinguish them effectively. This limitation becomes more evident with limited triplane resolution, where constrained spatial precision causes nearby anchors to share similar feature values. As illustrated in Fig.~\ref{fig2:triplane_viz} (top row), this ambiguity is particularly noticeable in facial regions and results in the loss of details in the rendered novel view.

From a triplane utilization perspective, anchor coordinates should ideally be spatially well distributed. In practice, however, the distribution of 3D anchor points is content-dependent and is adaptively determined during training through anchor growing. Geometrically complex regions progressively accumulate denser anchors, while simpler regions remain sparsely represented. To accommodate this variability, we introduce an axis-wise coordinate reshaper adjusting how 3D anchor points are projected onto the 2D triplanes. As illustrated in Fig.~\ref{fig1:flowchart} (blue box) and Fig.~\ref{fig2:triplane_viz} (bottom row), the reshaping operation maps densely clustered 3D anchors farther apart in the 2D triplane domain. This improves spatial coverage and feature separability, leading to improved rendering quality at novel views.

\subsection{Coordinate Reshaping Function}
Central to our method is the construction of an optimal axis-wise coordinate reshaping function. This function redistributes projected anchor coordinates across each axis range, expanding densely clustered regions while compressing sparse ones. As a result, the triplane domain is utilized more effectively without altering the underlying 3D geometry. We first introduce the transformation method for converting an input random variable into a uniform distribution.

Let the normalized anchor position of anchor $v$ be 
$\hat{\mathbf{x}}_v = (\hat{x}_v, \hat{y}_v, \hat{z}_v)$.
For each axis $a \in \{x,y,z\}$, we define the random variable $R_a$ 
associated with the scalar coordinate $\hat{a}_v$. 
Its cumulative distribution function (CDF) is given by
\begin{equation}
F_{R_a}(r) = P(R_a \le r),
\end{equation}
where $P(\cdot)$ denotes the probability measure.
We transform $R_a$ into a new random variable $Q_a$ via the CDF transform:
\begin{equation}
Q_a = F_{R_a}(R_a).
\end{equation}
To show that $Q_a$ follows a uniform distribution, we derive its CDF:
\begin{align}
F_{Q_a}(q) 
&= P(Q_a \le q) \\
&= P(F_{R_a}(R_a) \le q) \\
&= P(R_a \le F_{R_a}^{-1}(q)) \label{eq:monotonic} \\
&= F_{R_a}(F_{R_a}^{-1}(q)) \\
&= q. \label{eq:uniform_result}
\end{align}
The Eq. \eqref{eq:monotonic} follows from the monotone 
non-decreasing property of the CDF. 
From Eq. \eqref{eq:uniform_result}, it follows that 
$Q_a \sim \mathcal{U}(0,1)$.
Therefore, given samples of $R_a$ (i.e., normalized anchor coordinates 
along axis $a$), we can transform them into a uniformly distributed form.

Note that $R_a$ can be defined in two ways: using only the unique anchor coordinates along axis $a$, or treating all anchor coordinates—including duplicates—as samples from the empirical distribution. We adopt the latter. Under this interpretation, the transformation is applied to the full distribution of anchor points and accounts for the frequency of each coordinate value. The resulting mapping is effectively histogram-based, as the density of coordinates along each axis influences the transformation. Consequently, coordinates shared by many anchors are spread more strongly, since they affect the distinguishability of a larger portion of the anchors.

For CDF construction, histogram bins are determined using the Freedman--Diaconis (FD) rule, which is robust to skewness and outliers. The bin width for each axis $a \in \{x,y,z\}$ is defined as
\begin{equation}
h_a = 2 \frac{\mathrm{IQR}(R_a)}{N_{v}^{1/3}},
\qquad a \in \{x,y,z\}.
\end{equation}
where \(N_v\) denotes the number of anchors, and \(\mathrm{IQR}(\cdot)\) refers to the interquartile range. Given the bin width $h_a$, the number of bins over the normalized coordinate range $[0,1]$ is
\begin{equation}
B_{a} = \left\lceil \frac{1}{h_a} \right\rceil.
\end{equation}
The bin centers are uniformly spaced and defined as
\begin{equation}
c_i^a = \left(i - \frac{1}{2}\right) h_a,
\qquad i = 1,2,\dots,B_{a}.\label{eq:ci}
\end{equation}
The empirical CDF evaluated at each bin center is computed from the histogram counts as
\begin{equation}
F_{R_a}(c_i^a) 
= \frac{1}{N_v} \sum_{j=1}^{i} n_j^a,
\qquad i = 1,2,\dots,B_a,
\end{equation}
where $n_j^a$ denotes the number of samples of $R_a$ falling into the $j$-th bin. These empirical CDFs define the coordinate reshaping functions.
The CDF values evaluated at the bin centers are stored in axis-wise LUTs defined as
\begin{equation}
\mathrm{LUT}_a = \left\{ F_{R_a}(c_i^a) \;\middle|\; i = 1,2,\dots,B_a \right\}.
\end{equation}
The resulting LUTs (1) are used during training to reshape the coordinates for improved utilization of the triplane representation, (2) are transmitted in compact form within the bitstream, and (3) are decoded and reconstructed at the receiver to recover the transform function and apply the same coordinate reshaping to restore the volumetric representation. Note that only the empirical CDF values $F_{R_a}(c_i^a)$ are transmitted. 
The bin centers $c_i^a$ and bin width $h_a$ are not signaled, as they are uniformly spaced and can be deterministically derived from $B_a$.
\subsection{LUT signaling and Processing}

\textbf{\underline{LUT-based Coordinate Reshaping.}}
We describe how the LUT is applied to compute the projection mapping for anchor points onto the triplane representation. This procedure is applied both during training (prior to encoding) and after decoding during inference to ensure consistent coordinate reshaping and triplane feature extraction.

Given the LUT length $B_a$, the bin width is $h_a = \frac{1}{B_a}$, and the bin centers $c_i^a$ follow Eq.~\eqref{eq:ci}. The CDF is reconstructed via piecewise linear interpolation. For normalized anchor coordinates $\hat{\mathbf{x}}_v = (\hat{x}_v,\hat{y}_v,\hat{z}_v)$, the triplane-projected coordinates $(\tilde{x}_v,\tilde{y}_v,\tilde{z}_v)$ are computed axis-wise as
\begin{equation}
\tilde{a}_v = \xi(\hat{a}_v), \qquad a \in \{x,y,z\},
\label{eq:projection}
\end{equation}
where $i \in \{1,\dots,B_a\}$ is the bin index such that $\hat{a}_v \in [c_i^a, c_{i+1}^a]$, and
\begin{equation}
\xi(\hat{a}_v)
=
\frac{c_{i+1}^a - \hat{a}_v}{h_a}\,\mathrm{LUT}_a[i]
+
\frac{\hat{a}_v - c_i^a}{h_a}\,\mathrm{LUT}_a[i+1].
\end{equation}

\noindent\textbf{\underline{Metadata to Transmit.}} The LUTs are serialized into a one-dimensional array for transmission. The first three elements store the LUT lengths along each axis, $B_x$, $B_y$, and $B_z$, followed by the concatenated LUT values themselves. The number of LUT entries is $B_x + B_y + B_z$. Although the LUT values are originally represented as 32-bit floating-point numbers, they are quantized into fixed-point integers for improved bitstream efficiency. Consequently, the entire array is transmitted in integer form, with a total length of $3 + B_x + B_y + B_z$.

On the transmission side, we largely follow the TV-GS framework~\cite{tvgs}, which employs standard video codecs such as VVC and HEVC. The coordinate-reshaped triplanes replace the standard projection-based ones, and the corresponding LUT array is additionally signaled through high-level syntax (HLS) via the sequence parameter set (SPS).
\subsection{Training Strategies for Dynamic Scenes}
\label{sec:strategy_dynamic}
Gaussian Splatting methods employ adaptive density control mechanisms that grow or prune particles to optimize scene representation. Consequently, the anchor distribution changes over training iterations and across frames. Since our LUT is constructed from this distribution, such variations can alter the coordinate mapping to the triplane. As a result, the same 3D anchor position may be projected to different triplane locations, breaking its association with previously learned triplane features. This inconsistency is particularly problematic for dynamic scenes. To address this issue, we introduce stabilization strategies to ensure convergence and temporal stability.

\noindent\textbf{\underline{LUT Refresh Period (LRP).}} During training, the anchor distribution evolves due to anchor growth and pruning. Updating the LUT accordingly would cause the coordinate mapping to vary across iterations, resulting in inconsistent triplane projections and unstable convergence. Furthermore, frame-wise LUT updates would introduce structural fluctuations in the triplane representation, potentially degrading video compression efficiency.

To address this issue, we introduce the LUT Refresh Period (LRP), which aligns the LUT refresh schedule with the intra period used for compression. Since intra frames reset temporal dependencies, this alignment allows LUT updates to occur without degrading inter-coding efficiency. The LUT remains fixed within each LRP, and LUTs are derived independently at the beginning of each LRP. 

At the initial frame of each LRP, we initialize anchor positions following the Stage-1 strategy of TV-GS~\cite{tvgs}, which bootstraps anchors from the explicit Scaffold-GS representation~\cite{sgs} to properly populate the anchor distribution. We then perform a 15k-iteration warm-up phase that jointly optimizes the MLPs, triplanes, and anchor positions to adapt the anchors to the implicit representation. This warm-up ensures that the LUT is derived from anchors already optimized for the triplane–MLP framework. Afterward, we construct the LUT from the optimized anchors and proceed with the main training while keeping the LUT fixed throughout the LRP. Although anchors may subsequently move, be added, or be pruned within the LRP, they all undergo a consistent coordinate transformation defined by the fixed LUT.

\begin{figure}[t]
  \centering

   \includegraphics[width=1.0\linewidth]{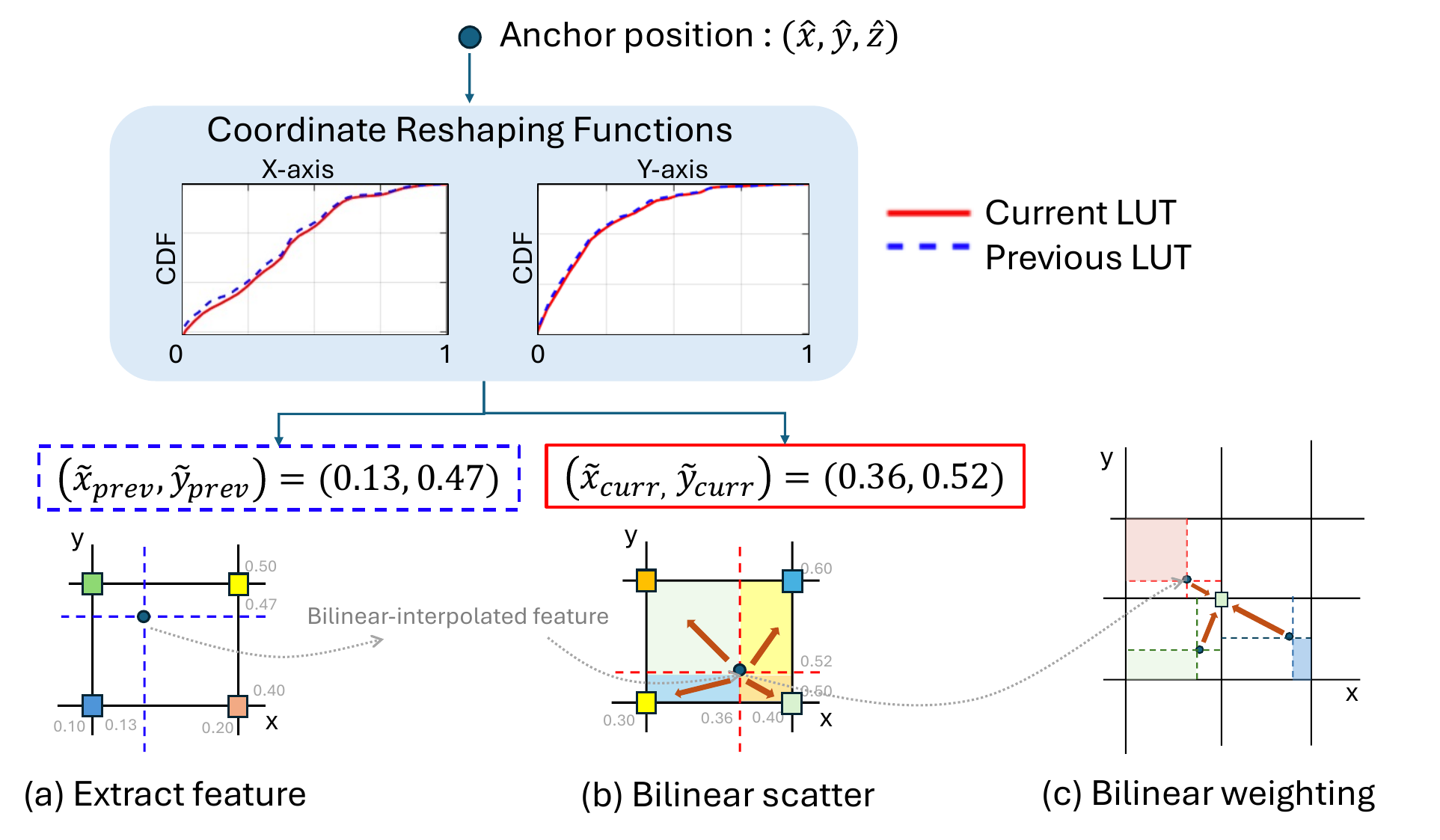}

    \caption{
    Procedures for transferring triplane features from the previous LUT to the current LUT. (a) Extract features from the previous LUT triplane through bilinear interpolation. (b) Transfer features to the current LUT triplane through bilinear scatter. (c) Apply bilinear weights when multiple anchors contribute to the same triplane grid locations.}
   \label{fig3:featTransfer}
\end{figure}

\noindent\textbf{\underline{Triplane Feature Transfer Across LUTs}}
TV-GS~\cite{tvgs} re-initializes triplanes from the previous frame to preserve temporal consistency. However, at LRP boundaries the LUT changes, modifying the coordinate mapping onto the triplanes. As a result, previously optimized triplane features no longer align with the new coordinate space, and direct re-initialization breaks the anchor--feature correspondence. To ensure correct initialization, features must therefore be transferred across LUTs.

Let $V$ denote the set of all anchors, $v \in V$ the anchor index,
$J \in \{XY,XZ,YZ\}$ the triplane index, and $t$ the frame index.
For triplane $J$, let $(\tilde{m}_{v,t}^J,\tilde{n}_{v,t}^J)$ denote the reshaped projected coordinates of anchor $v$.
Under the previous frame's LUT (blue dashed line), the normalized anchor $\hat{\mathbf{x}}_v$ is projected via Eq.~\eqref{eq:projection} to $(\tilde{m}_{v,t-1}^J,\tilde{n}_{v,t-1}^J)$, from which features $\mathbf{f}_{J,v,t-1}^{D}$ and $\mathbf{f}_{J,v,t-1}^{A}$ are obtained by bilinear interpolation (Fig.~\ref{fig3:featTransfer}(a)).
Under the current LUT (red line),
the same anchor maps to
$(\tilde{m}_{v,t}^{J},\tilde{n}_{v,t}^{J})$.
We therefore interpolate features from the previous triplane
and transfer them to the new coordinates
to initialize the current triplane (Fig.~\ref{fig3:featTransfer}(b)).
Here, we describe the feature transfer process on the $XY$ displacement triplane.
The same process applies to the $XZ$ and $YZ$ displacement triplanes and to the three attribute triplanes.
For each anchor $v \in V$, we bilinearly scatter $\mathbf{f}_{J,v,t-1}^{D}$ to the four neighboring grid locations of the current projected position $(\tilde{m}_{v,t}^{J},\tilde{n}_{v,t}^{J})$, updating the accumulated plane $\hat{\mathbf{M}}_{J,t}^{D}$ as
\begin{equation}
\hat{\mathbf{M}}_{J,t}^{D}(\chi_p,\gamma_q)
\;{+}{=}\;
w_{pq}^v \, \mathbf{f}_{J,v,t-1}^{D},
\quad p,q \in \{1,2\},
\label{eq21}
\end{equation}
where $(\chi_p,\gamma_q)$ are the four grid neighbors of
$(\tilde{m}_{v,t}^{J},\tilde{n}_{v,t}^{J})$
and $w_{pq}^v$ are standard bilinear weights.

As illustrated in Fig.~\ref{fig3:featTransfer}(c), multiple anchors may
contribute to the same grid location during bilinear scatter.
We therefore accumulate a weight map $\mathbf{W}_{J,t}$ using the same
bilinear weights:
\begin{equation}
\mathbf{W}_{J,t}(\chi_p,\gamma_q)
\;{+}{=}\;
w_{pq}^v,
\quad v \in V,\; p,q \in \{1,2\}.
\label{eq22}
\end{equation}
Aggregating contributions from all anchors $v \in V$
produces the accumulated feature plane $\hat{\mathbf{M}}_{J,t}^{D}$
and the total weight map $\mathbf{W}_{J,t}$.
Here, $(m,n)$ denotes a generic grid location on triplane $J$.
The final displacement triplane is obtained by normalizing the accumulated feature plane with the total weight map:
\begin{equation}
\mathbf{M}_{J,t}^{D}(m,n)
=
\frac{\hat{\mathbf{M}}_{J,t}^{D}(m,n)}
{\mathbf{W}_{J,t}(m,n)+\delta},
\quad J \in \{XY,XZ,YZ\},
\label{eq23}
\end{equation}
where $\delta=10^{-6}$ prevents division by zero.
The attribute triplanes $\mathbf{M}_{J,t}^{A}$ are computed analogously.

The transferred triplanes $\mathbf{M}_{J,t}^{D}$ and
$\mathbf{M}_{J,t}^{A}$ serve as initialization for the current frame
and are subsequently fine-tuned during training using the current LUT.

\noindent\textbf{\underline{Triplane Consistency Loss}}
We largely follow the loss formulation of TV-GS~\cite{tvgs}, which combines
image reconstruction, neural Gaussian volume regularization,
rate penalty, and triplane temporal consistency:
\begin{equation}
\mathcal{L}_{\text{TVGS}}
=
\mathcal{L}_{1}
+ \lambda_{\text{SSIM}}\mathcal{L}_{\text{SSIM}}
+ \lambda_{\text{vol}}\mathcal{L}_{\text{vol}}
+ \lambda_{\text{rate}}\mathcal{L}_{\text{rate}}
+ \lambda_{\text{tc}}\mathcal{L}_{\text{tc}}.
\end{equation}
Here $\mathcal{L}_{1}$ and $\mathcal{L}_{\text{SSIM}}$ enforce render fidelity, $\mathcal{L}_{\text{vol}}$ regularizes the
neural Gaussian volumes~\cite{sgs}, $\mathcal{L}_{\text{rate}}$
penalizes bitrate, and $\mathcal{L}_{\text{tc}}$ enforces triplane
temporal consistency. Further details follow TV-GS~\cite{tvgs}.

Triplane representations benefit from temporal coherence by enforcing
consistency between triplanes of adjacent frames.
In TV-GS, this inter-consistency loss is directly computed between
triplanes of successive frames.
In our setting, however, LUT updates may alter the coordinate mapping
between 3D anchors and triplane grids, causing spatial misalignment
between triplanes across frames.
As a result, temporal consistency must be handled differently
depending on whether frames lie within the same LRP or across LRP
boundaries.

Let $\mathbf{M}_{J,t-1}^{D}$ and $\mathbf{M}_{J,t-1}^{A}$ denote the
previous frame’s displacement and attribute triplanes, and
$\tilde{\mathbf{M}}_{J,t}^{D}$ and $\tilde{\mathbf{M}}_{J,t}^{A}$ the
current frame’s under-training triplanes.
To unify both cases, we define a reference triplane
$\bar{\mathbf{M}}_{J,t}^{(\cdot)}$ as
\begin{equation}
\bar{\mathbf{M}}_{J,t}^{(\cdot)} =
\begin{cases}
\mathbf{M}_{J,t-1}^{(\cdot)}, & \text{within LRP},\\
\mathbf{M}_{J,t}^{(\cdot)}, & \text{across LRP},
\end{cases}
\end{equation}
where $\mathbf{M}_{J,t}^{(\cdot)}$ denotes the feature-transferred
previous triplane obtained using the procedure in
Eqs.~\eqref{eq21}--\eqref{eq23}.
Within an LRP, the LUT remains fixed and the loss reduces to the
standard TV-GS formulation, while across LRPs the transferred
triplanes align the coordinate spaces before accounting consistency.
The triplane consistency loss is then computed as
\begin{equation}
\mathcal{L}_{\text{tc}}
=
\sum_{J \in \{XY,XZ,YZ\}}
\left(
\left\|
\tilde{\mathbf{M}}_{J,t}^{D} - \bar{\mathbf{M}}_{J,t}^{D}
\right\|_1
+
\left\|
\tilde{\mathbf{M}}_{J,t}^{A} - \bar{\mathbf{M}}_{J,t}^{A}
\right\|_1
\right).
\end{equation}
This encourages triplane inter-consistency both within and
across LRPs under aligned coordinate spaces, ensuring feature
coherence and stable rendering quality.

\section{Experiments}
\subsection{Experimental Settings}
\noindent\textbf{\underline{Dataset}} We conducted experiments on three sequences from the MPEG~\cite{mpeggsc_july25}, SelfCap~\cite{xu2024longvolcap} datasets. \textit{Bartender} and \textit{Cinema} from the MPEG dataset contain 21 views at a resolution of 1920$\times$1080. \textit{Bar-release} from the SelfCap dataset contains 18 views at 3760$\times$2110 resolution, which we downsampled to half resolution. For all sequences, we evaluated 64 frames and used the 9th and 11th views as the test views.

\noindent\textbf{\underline{Implementation Details}} We used a voxel size $\epsilon = 0.005$ and a triplane representation with dimensions $(c,h,w)=(8,512,512)$. The loss weights are set to $\lambda_{\text{SSIM}}=0.2$, $\lambda_{\text{vol}}=0.01$, $\lambda_{\text{tc}}=0.05$, and $\lambda_{\text{rate}}=0.001$. The LRP is set to 64 to focus the rate--distortion (RD) performance evaluation within an LRP. The behavior across LRPs and the effect of feature transfer are evaluated in the ablation study.

\noindent\textbf{\underline{Video Coding Configurations}}
To encode the triplanes of TV-GS and the proposed method, we use the VVC reference software (VTM-23.0). Experiments are conducted under the Low-Delay P (LDP) configuration with $QP\in \{7,12,17,22\}$. All in-loop filters and temporal filters are disabled.

\subsection{Evaluation Results}
\begin{figure}[t]
  \centering

   \includegraphics[width=1.0\linewidth]{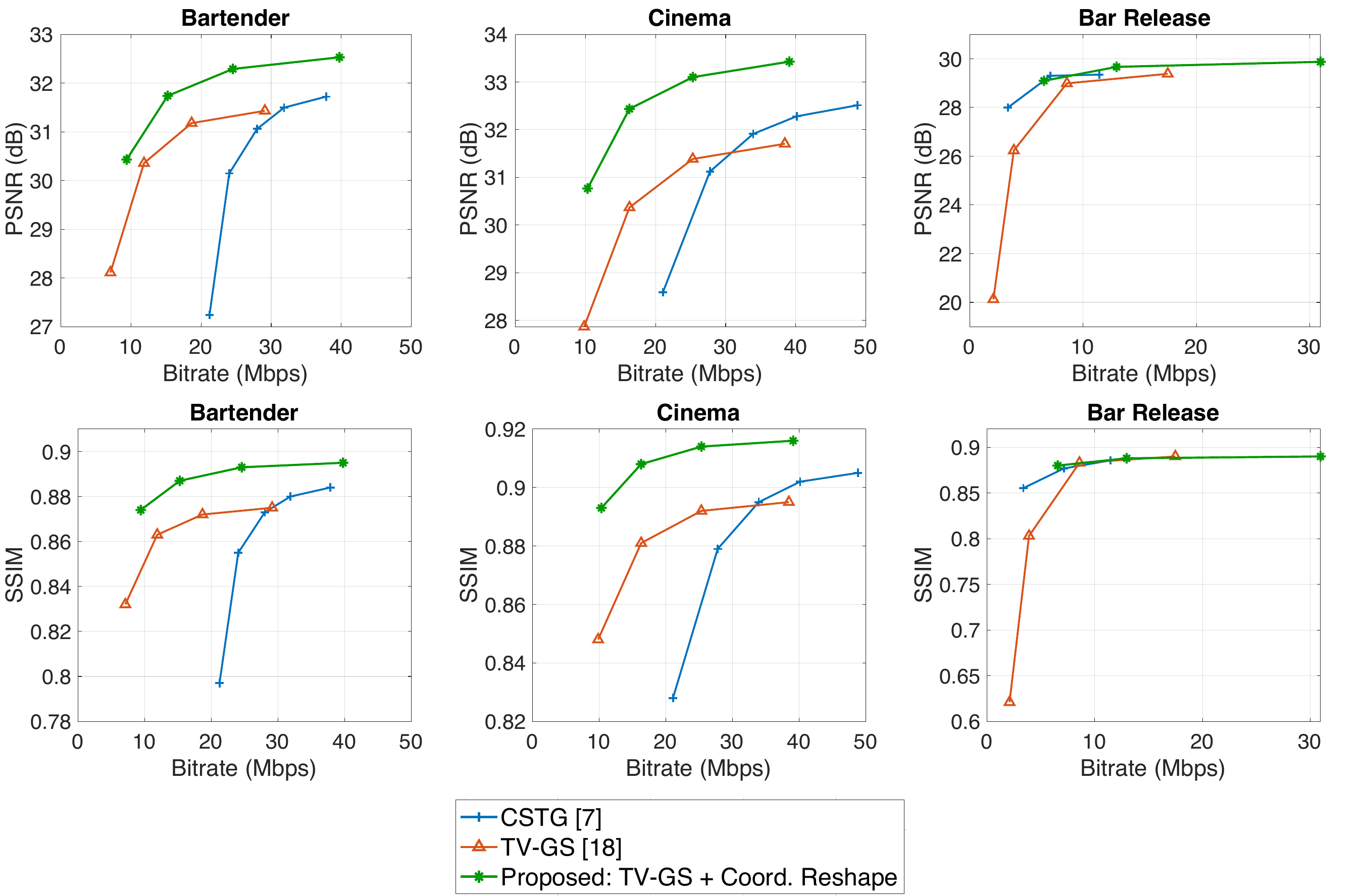}

   \caption{
    Rate–Distortion (RD) performance. The top row shows PSNR RD plots, and the bottom row shows SSIM RD plots. }
   \label{fig4:RD plot}
\end{figure}

We compare our method with two state-of-the-art dynamic Gaussian splatting compression methods, TV-GS~\cite{tvgs} and CSTG~\cite{cstg}. Fig.~\ref{fig4:RD plot} presents the RD curves of the compared methods. The top row shows the PSNR RD plot, while the bottom row shows the SSIM RD plot. Overall, the proposed method demonstrates competitive performance and shows improvements over the other methods in most cases.
For the \textit{Bar-release} sequence, which contains relatively small motion, the performance gap among the methods is small. In this case, CSTG slightly outperforms TV-GS, while the proposed method still improves upon TV-GS and yields RD performance comparable to CSTG. For sequences with larger motion magnitudes, such as \textit{Cinema} and \textit{Bartender}, the proposed method shows more significant improvements over the other approaches. This can be attributed to the method's effective use of the given triplane resolution, together with the video codec's ability to exploit temporal redundancy in the triplane video. 

\begin{figure}[t]
  \centering

   \includegraphics[width=1.0\linewidth]{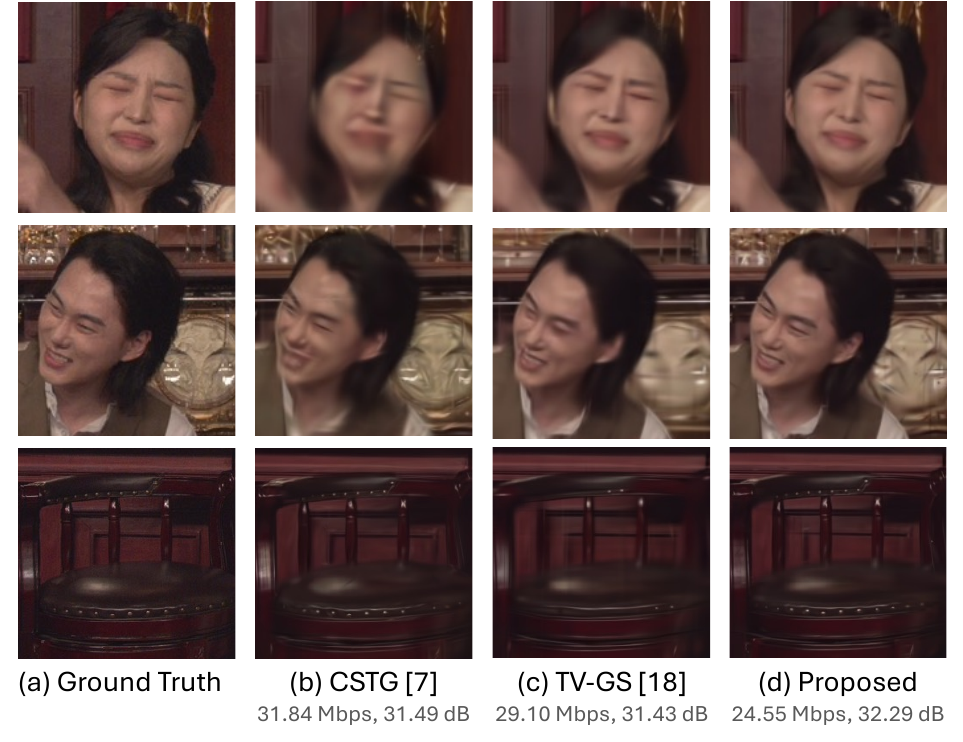}

   \caption{
    Visual comparison of the rendered test views for the \textit{Bartender} sequence. }
   \label{fig5:Vis comp}
   
\end{figure}

\begin{figure}[t]
  \centering

   \includegraphics[width=1.0\linewidth]{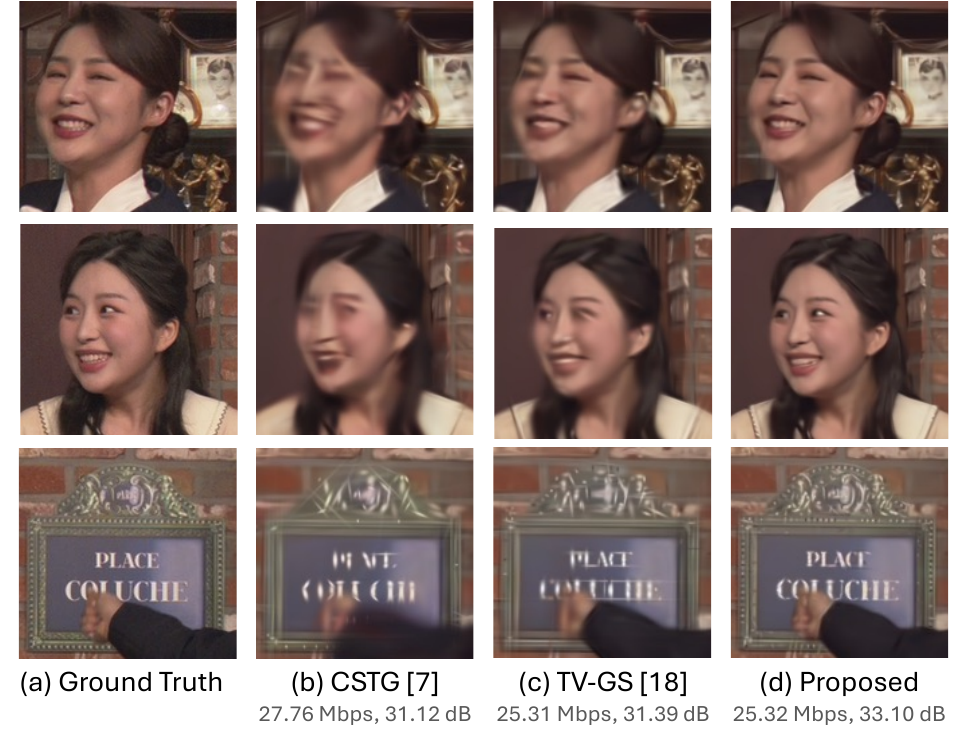}

   \caption{
    Visual comparison of the rendered test views for the \textit{Cinema} sequence. }
   \label{fig6:Vis comp2}
\end{figure}

Figs.~\ref{fig5:Vis comp} and \ref{fig6:Vis comp2} show rendered test views of the \textit{Bartender} and \textit{Cinema} sequences at around 25--30 Mbps. For \textit{Bartender}, the proposed method achieves about 0.8~dB higher PSNR than the competing methods, while reducing bitrate by 7.29~Mbps and 4.55~Mbps compared with CSTG and TV-GS, respectively. For \textit{Cinema}, the proposed method achieves 1.71~dB higher PSNR than TV-GS at a similar bitrate, and 1.98~dB higher PSNR than CSTG while reducing bitrate by 2.44~Mbps. Visually, CSTG loses foreground details, resulting in noticeable blurring in face regions, while TV-GS tends to lose background textures; for example, the nails on the chairs in \textit{Bartender} and the text on the sign in \textit{Cinema} are not well preserved. In contrast, the proposed method preserves finer details in both foreground and background, likely due to improved feature distinguishability enabled by the proposed coordinate reshaping.

\subsection{Ablation Studies}
\noindent\textbf{\underline{Triplane Efficiency via Coordinate Reshaping}} 
To analyze the effect of coordinate reshaping on triplane utilization, we conduct an ablation study on triplane resolution. We first evaluate the rendering performance using the full triplane resolution, where the resolution is chosen such that anchors map to distinct triplane grids, providing the highest feature distinguishability. We then reduce the triplane resolution through subsampling and evaluate how coordinate reshaping affects the ability to preserve volumetric representation quality.

The maximum triplane resolution along the $x$-, $y$-, and $z$-axes, denoted $r_a$, is defined as
\begin{equation}
r_a = \left\lfloor \frac{a_{\max} - a_{\min}}{\epsilon} + 0.5 \right\rfloor,
\qquad a \in \{x, y, z\},
\label{eq:fullRes}
\end{equation}
where $a_{\min}$ and $a_{\max}$ denote the spatial bounds of the 3D scene along axis $a$, and $\epsilon$ represents the voxel size that determines the spatial grid on which anchors are placed.

\begin{table*}[t]
\centering
\caption{Ablation study on the effect of triplane resolution and coordinate reshaping.}
\label{tab:triplane_ablation}
\setlength{\tabcolsep}{4pt}
\renewcommand{\arraystretch}{1.05}
\begin{tabular}{l l c c c c}
\hline
Sequence & Configuration & Anchors & PSNR (dB) & Triplane dims (X/Y/Z) & LUT coeff (x/y/z) \\
\hline

\multirow{3}{*}{Guitarman}
& Full resolution triplane & \multirow{3}{*}{25358} & 36.50 & (1234/1393/1726) & -- \\
& Quarter resolution triplane &  & 35.21 & \multirow{2}{*}{(308/348/431)} & -- \\
& Quarter resolution + coord. reshaping &  & 36.30 &  & 235 (102/69/64) \\
\hline

\multirow{3}{*}{Banjoman}
& Full resolution triplane & \multirow{3}{*}{18633} & 35.38 & (945/1553/1768) & -- \\
& Quarter resolution triplane &  & 33.24 & \multirow{2}{*}{(236/388/442)} & -- \\
& Quarter resolution + coord. reshaping &  & 35.39 &  & 246 (121/69/56) \\
\hline

\multirow{3}{*}{EggTechTest}
& Full resolution triplane & \multirow{3}{*}{38751} & 28.41 & (1339/1678/1632) & -- \\
& Quarter resolution triplane &  & 27.35 & \multirow{2}{*}{(334/419/408)} & -- \\
& Quarter resolution + coord. reshaping &  & 28.14 &  & 333 (119/99/115) \\
\hline
\label{tab1:ablation}
\end{tabular}
\end{table*}

Table~\ref{tab1:ablation} presents the ablation results on three multi-view contents, each containing 50 views at a resolution of $1620\times3072$. Test views are selected at intervals of 8. The voxel size used during training is set to $\epsilon=0.01$. The full-resolution triplane dimensions are computed using Eq.~\eqref{eq:fullRes}. We additionally train the representation using one-quarter of this resolution, both with and without coordinate reshaping. 

Results in Table \ref{tab1:ablation} show that directly subsampling the available triplane resolution without coordinate reshaping leads to a significant drop in rendering performance compared to the full-resolution case. However, applying coordinate reshaping effectively recovers rendering performance by improving the utilization of the available quarter-resolution triplanes. This improvement requires transmitting additional LUT coefficient metadata to define the reshaping function. Nevertheless, given the 1/16 area reduction for each feature plane, these are relatively small arrays to send compared to the amount of triplane data saved. Overall, coordinate reshaping enables maintaining representation capability while using more compact triplanes.

\begin{figure}[t]
  \centering

   \includegraphics[width=1.0\linewidth]{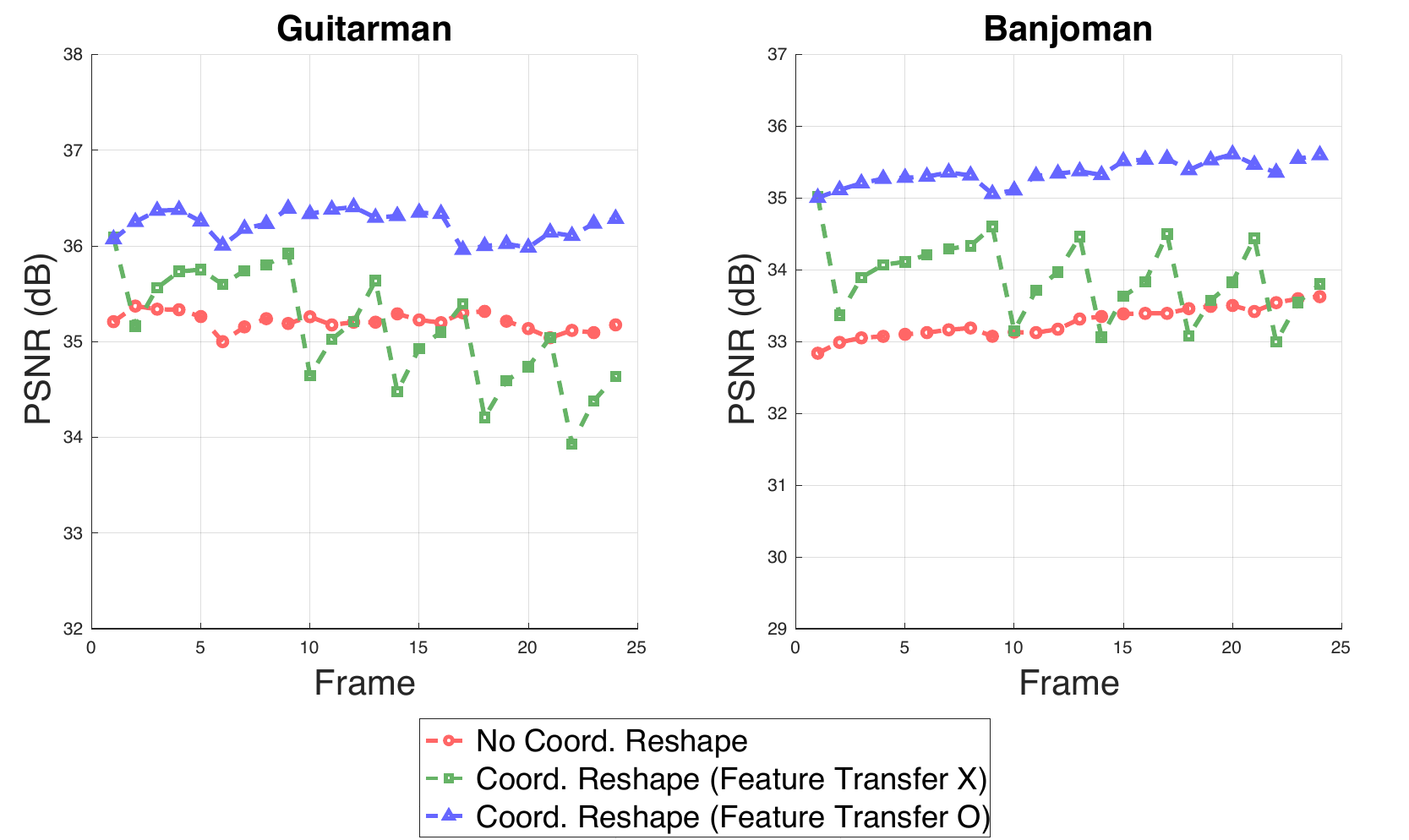}
    \caption{
Ablation of coordinate reshaping with and without feature transfer under LUT updates following anchor density adjustments. Reshaping with feature transfer (blue) consistently outperforms reshaping without transfer (green) and the no-reshape baseline (red).
    }
   \label{fig6:featTransfer}
\end{figure}

\noindent\textbf{\underline{Effect of Triplane Feature Transfer}}
In this section, we evaluate the effectiveness of the proposed triplane feature transfer method discussed in Sec. \ref{sec:strategy_dynamic}. In practice, the LRP is typically defined over a group of frames (e.g., an intra period) to ensure consistent mapping to the triplane and stable triplane structures that benefit inter coding.

To evaluate robustness under more challenging conditions, we allow more frequent LUT updates. Anchor adjustment (growing or pruning) is enabled using window size $w = 8$ with the overlap sliding window (OSW) strategy in \cite{tvgs}. Specifically, anchors are first adjusted at the period of eight frames, after which anchor updates occur every four frames. The LUT is set to update according to the anchor adjustment schedule, resulting in more frequent updates than in intra-period-based settings.

Fig.~\ref{fig6:featTransfer} shows the results for the quarter-resolution triplane configuration presented in Table~\ref{tab1:ablation} for the \textit{Guitarman} and \textit{Banjoman} sequences. The red curve represents the baseline case without coordinate reshaping, the green curve corresponds to coordinate reshaping without triplane feature transfer, and the blue curve shows coordinate reshaping with the triplane feature transfer enabled.
The results demonstrate that without feature transfer, the model struggles to converge due to poor triplane initialization after LUT updates. In contrast, incorporating feature transfer stabilizes training and improves temporal consistency. Consequently, coordinate reshaping with feature transfer not only mitigates convergence issues but also significantly outperforms the no-reshaping baseline, achieving PSNR gains of 1 to 2 dB and demonstrating its ability to effectively utilize limited triplane resolution while maintaining stable performance under LUT variations.

\section{Conclusion}
\label{sec5}


In this paper, we introduced a coordinate reshaping method for triplane-based representations that adaptively remaps 3D anchor coordinates to make more efficient use of limited triplane space. By assigning more triplane area to regions with a high concentration of anchor points, the method improves feature separability and enables high-quality novel view synthesis at reduced resolution. Combined with a compact LUT-based design and training strategies tailored for dynamic scenes, our approach maintains stable volumetric representation performance while significantly reducing the required data size, offering a scalable and deployable solution for real-world volumetric applications.
{
    \small
    \bibliographystyle{unsrtnat}
    \bibliography{main}

@String(CVPR= {IEEE Conf. Comput. Vis. Pattern Recog.})

@String(ICCV= {Int. Conf. Comput. Vis.})

@String(TOG= {ACM Trans. Graph.})

@String(CVPR  = {CVPR})

@String(ICCV  = {ICCV})

@String(TOG   = {ACM TOG})

@article{3DGS,
  title={3{D} {G}aussian Splatting for Real-Time Radiance Field Rendering.},
  author={Kerbl, Bernhard and Kopanas, Georgios and Leimk{\"u}hler, Thomas and Drettakis, George},
  journal={ACM Trans. Graph.},
  volume={42},
  number={4},
  pages={139--1},
  year={2023}
}

@inproceedings{sgs,
  title={Scaffold-{GS}: Structured 3{D} {G}aussians for view-adaptive rendering},
  author={Lu, Tao and Yu, Mulin and Xu, Linning and Xiangli, Yuanbo and Wang, Limin and Lin, Dahua and Dai, Bo},
  booktitle={Proceedings of the IEEE/CVF CVPR},
  pages={20654--20664},
  year={2024}
}

@INPROCEEDINGS{tvgs,
  author={Kathariya, Birendra and Lee, Dae Yeol and Huang, Tsung-Wei and Shao, Tong and Yin, Peng and Su, Guan-Ming},
  booktitle={2026 International Conference on Computing, Networking and Communications (ICNC)}, 
  title={T{V-GS}: Triplane Video-based Dynamic 3{D} {G}aussian Splatting Representation for 2{D} Video Coding}, 
  year={2026},
  volume={},
  number={},
  pages={}
  
}

@inproceedings{survey1,
  title={Gaussian Splatting: State-of-The-Arts and Future Trends},
  author={Kathariya, Birendra and Lee, Dae Yeol and Huang, Tsung-Wei and Shao, Tong and Yin, Peng and Su, Guan-Ming},
  booktitle={2025 International Conference on Computing, Networking and Communications (ICNC)},
  pages={876--881},
  year={2025},
  organization={IEEE}
}

@article{survey2,
  title={3d gaussian splatting: Survey, technologies, challenges, and opportunities},
  author={Bao, Yanqi and Ding, Tianyu and Huo, Jing and Liu, Yaoli and Li, Yuxin and Li, Wenbin and Gao, Yang and Luo, Jiebo},
  journal={IEEE Transactions on Circuits and Systems for Video Technology},
  volume={35},
  number={7},
  pages={6832--6852},
  year={2025},
  publisher={IEEE}
}

@inproceedings{survey3,
  title={3dgs. zip: A survey on 3d gaussian splatting compression methods},
  author={Bagdasarian, Milena T and Knoll, Paul and Li, Y and Barthel, Florian and Hilsmann, Anna and Eisert, Peter and Morgenstern, Wieland},
  booktitle={Computer Graphics Forum},
  volume={44},
  number={2},
  pages={e70078},
  year={2025},
  organization={Wiley Online Library}
}

@inproceedings{hac,
	title={Hac: Hash-grid assisted context for 3d gaussian splatting compression},
	author={Chen, Yihang and Wu, Qianyi and Lin, Weiyao and Harandi, Mehrtash and Cai, Jianfei},
	booktitle={Proc. Eur. Conf. Comput. Vis.},
	pages={422--438},
	year={2025},
	organization={Springer}
}

@inproceedings{luiten2023dynamic,
  title={Dynamic 3{D} {G}aussians: Tracking by Persistent Dynamic View Synthesis},
  author={Luiten, Jonathon and Kopanas, Georgios and Leibe, Bastian and Ramanan, Deva},
  booktitle={3DV},
  year={2024}
}

@InProceedings{Yang_2024_CVPR,
    author    = {Yang, Ziyi and Gao, Xinyu and Zhou, Wen and Jiao, Shaohui and Zhang, Yuqing and Jin, Xiaogang},
    title     = {Deformable 3{D} {G}aussians for High-Fidelity Monocular Dynamic Scene Reconstruction},
    booktitle = {Proceedings of the IEEE/CVF CVPR},
    month     = {June},
    year      = {2024},
    pages     = {20331-20341}
}

@inproceedings{li2024spacetime,
  title={Spacetime {G}aussian feature splatting for real-time dynamic view synthesis},
  author={Li, Zhan and Chen, Zhang and Li, Zhong and Xu, Yi},
  booktitle={Proceedings of the IEEE/CVF CVPR},
  pages={8508--8520},
  year={2024}
}

@inproceedings{wu20244d,
  title={4{D} {G}aussian splatting for real-time dynamic scene rendering},
  author={Wu, Guanjun and Yi, Taoran and Fang, Jiemin and Xie, Lingxi and Zhang, Xiaopeng and Wei, Wei and Liu, Wenyu and Tian, Qi and Wang, Xinggang},
  booktitle={Proceedings of the IEEE/CVF CVPR},
  pages={20310--20320},
  year={2024}
}

@article{bross2021developments,
  title={Developments in international video coding standardization after AVC, with an overview of versatile video coding (VVC)},
  author={Bross, Benjamin and Chen, Jianle and Ohm, Jens-Rainer and Sullivan, Gary J and Wang, Ye-Kui},
  journal={Proc. IEEE},
  volume={109},
  number={9},
  pages={1463--1493},
  year={2021},
  publisher={IEEE}
}

@inproceedings{alakuijala2020benchmarking,
  title={Benchmarking JPEG XL image compression},
  author={Alakuijala, Jyrki and Boukortt, Sami and Ebrahimi, Touradj and Kliuchnikov, Evgenii and Sneyers, Jon and Upenik, Evgeniy and Vandevenne, Lode and Versari, Luca and Wassenberg, Jan},
  booktitle={Optics, Photonics and Digital Tech. for Imaging Applications VI},
  volume={11353},
  pages={187--206},
  year={2020},
  organization={SPIE}
}

@inproceedings{sog,
  title={Compact 3d scene representation via self-organizing gaussian grids},
  author={Morgenstern, Wieland and Barthel, Florian and Hilsmann, Anna and Eisert, Peter},
  booktitle={Proc. Eur. Conf. Comput. Vis.},
  pages={18--34},
  year={2025},
  organization={Springer}
}

@article{v3,
  title={V\^{} 3: Viewing Volumetric Videos on Mobiles via Streamable 2D Dynamic Gaussians},
  author={Wang, Penghao and Zhang, Zhirui and Wang, Liao and Yao, Kaixin and Xie, Siyuan and Yu, Jingyi and Wu, Minye and Xu, Lan},
  journal={ACM Trans. Graph.},
  volume={43},
  number={6},
  pages={1--13},
  year={2024},
  publisher={ACM New York, NY, USA}
}

@book{Salomon:2007:DCC,
    author = {Salomon, David},
    address = {London},
    booktitle = {Data Compression: The Complete Reference},
    edition = {4th},
    isbn = {9781846286032},
    language = {eng},
    publisher = {Springer},
    title = {Data Compression: The Complete Reference},
    year = {2007},
    doi={https://doi.org/10.1007/978-1-84628-603-2}
}

@ARTICLE{6316136,
	author={Sullivan, Gary J. and Ohm, Jens-Rainer and Han, Woo-Jin and Wiegand, Thomas},
	journal={IEEE Trans. Circuits Syst. Video Technol.}, 
	title={Overview of the High Efficiency Video Coding ({HEVC}) Standard}, 
	year={2012},
	volume={22},
	number={12},
	pages={1649-1668},
	doi={10.1109/TCSVT.2012.2221191}}

@ARTICLE{9503377,
	author={Bross, Benjamin and Wang, Ye-Kui and Ye, Yan and Liu, Shan and Chen, Jianle and Sullivan, Gary J. and Ohm, Jens-Rainer},
	journal={IEEE Trans. Circuits Syst. Video Technol.}, 
	title={Overview of the Versatile Video Coding ({VVC}) Standard and its Applications}, 
	year={2021},
	volume={31},
	number={10},
	pages={3736-3764},
	doi={10.1109/TCSVT.2021.3101953}}

@ARTICLE{mpeggsc_july25,
	journal={ISO/IEC JTC 1/SC 29/WG 7, Document no. N1292}, 
	title={Draft {CTC} for {G}aussian Splat Coding}, 
	year={2025},
    month={July},
}

@Article{xu2024longvolcap,
  author  = {Xu, Zhen and Xu, Yinghao and Yu, Zhiyuan and Peng, Sida and Sun, Jiaming and Bao, Hujun and Zhou, Xiaowei},
  title   = {Representing Long Volumetric Video with Temporal {G}aussian Hierarchy},
  journal = {ACM Transactions on Graphics},
  number  = {6},
  volume  = {43},
  month   = {November},
  year    = {2024},
  url     = {https://zju3dv.github.io/longvolcap}
}

@article{Graziosi2020AnOO,
  title={An overview of ongoing point cloud compression standardization activities: video-based ({V-PCC}) and geometry-based ({G-PCC})},
  author={Danillo Bracco Graziosi and Ohji Nakagami and Shinroku Kuma and Alexandre Zaghetto and Teruhiko Suzuki and Ali J. Tabatabai},
  journal={APSIPA Trans. Signal Inf. Process.},
  year={2020},
  volume={9},
}

@article{cstg,
  title={Compact 3{D} {G}aussian Splatting for Static and Dynamic Radiance Fields},
  author={Lee, Joo Chan and Rho, Daniel and Sun, Xiangyu and Ko, Jong Hwan and Park, Eunbyung},
  journal={arXiv preprint arXiv:2408.03822},
  year={2024}
}

@article{merf,
  title={Merf: Memory-efficient radiance fields for real-time view synthesis in unbounded scenes},
  author={Reiser, Christian and Szeliski, Rick and Verbin, Dor and Srinivasan, Pratul and Mildenhall, Ben and Geiger, Andreas and Barron, Jon and Hedman, Peter},
  journal={ACM Transactions on Graphics (ToG)},
  volume={42},
  number={4},
  pages={1--12},
  year={2023},
  publisher={ACM New York, NY, USA}
}

@article{contraction2,
  title={Generalizable Dynamic Radiance Field in Egocentric View},
  author={QI, DI and Yang, Tong and Wang, Beining and Zhang, Xiangyu and Zhang, Wenqiang}
}

@InProceedings{Niedermayr_2024_CVPR,
    author    = {Niedermayr, Simon and Stumpfegger, Josef and Westermann, R\"udiger},
    title     = {Compressed 3{D} {G}aussian Splatting for Accelerated Novel View Synthesis},
    booktitle = {Proceedings of the IEEE/CVF CVPR},
    month     = {June},
    year      = {2024},
    pages     = {10349-10358}
}

@InProceedings{lee2025compression3dgaussiansplatting,
    author    = {Lee, Soonbin and Shu, Fangwen and Sanchez, Yago and Schierl, Thomas and Hellge, Cornelius},
    title     = {Compression of 3{D} {G}aussian Splatting with Optimized Feature Planes and Standard Video Codecs},
    booktitle = {Proceedings of the IEEE/CVF International Conference on Computer Vision (ICCV)},
    month     = {October},
    year      = {2025},
    pages     = {25496-25505}
}

@inproceedings{mipnerf360,
  title={Mip-nerf 360: Unbounded anti-aliased neural radiance fields},
  author={Barron, Jonathan T and Mildenhall, Ben and Verbin, Dor and Srinivasan, Pratul P and Hedman, Peter},
  booktitle={Proceedings of the IEEE/CVF conference on computer vision and pattern recognition},
  pages={5470--5479},
  year={2022}
}
}


\end{document}